\documentclass[10pt,letterpaper]{article}
\ifdefined\pdfminorversion\pdfminorversion=7\relax\fi
\PassOptionsToPackage{table}{xcolor}
\usepackage[preprint]{rlc}

\usepackage{microtype,graphicx,booktabs}
\usepackage{array,ragged2e,multirow,xspace,tabularx}
\usepackage{needspace,float}
\usepackage[nointegrals]{wasysym}
\usepackage{amsmath,amssymb,mathtools,amsthm}
\usepackage[skins]{tcolorbox}
\usepackage{enumitem}
\setlist[itemize]{leftmargin=1.5em,itemsep=2pt,topsep=2.5pt,parsep=0pt}
\usepackage{xurl}
\usepackage[skip=4pt,font=small,labelfont=bf]{caption}
\usepackage[hyperfootnotes=false]{hyperref}

\theoremstyle{definition}

\newcolumntype{P}[1]{>{\RaggedRight\arraybackslash}p{#1}}
\newcommand{\ourgym}{\textbf{\emph{Physical~RSI~Gym}}\xspace}

\definecolor{rqnavy}{HTML}{203A5F}
\definecolor{rqbackground}{HTML}{F0F3F7}

\newtcolorbox{rqbox}{
    enhanced,
    blanker,
    borderline west={2pt}{0pt}{rqnavy},
    left=6pt,
    right=0pt,
    top=1pt,
    bottom=1pt,
    before skip=6pt,
    after skip=3pt,
    fontupper=\bfseries\raggedright,
    colupper=rqnavy
}

\newcommand{\researchquestion}[2]{%
    \Needspace{5\baselineskip}%
    \begin{rqbox}
    \textcolor{rqnavy}{RQ#1.} #2
    \end{rqbox}
}

\definecolor{takeawayred}{HTML}{A64B4B}
\definecolor{takeawayline}{HTML}{D98C8C}

\newtcolorbox{takeawaybox}{
    enhanced,
    blanker,
    borderline west={2pt}{0pt}{takeawayline},
    left=6pt,
    right=0pt,
    top=1pt,
    bottom=1pt,
    before skip=6pt,
    after skip=3pt,
    fontupper=\bfseries\raggedright,
    colupper=takeawayred
}

\newcommand{\takeaway}[2]{%
    \Needspace{5\baselineskip}%
    \begin{takeawaybox}
    Takeaway~#1. #2
    \end{takeawaybox}
}

\hypersetup{
    pdftitle={Physical RSI Gym: An Evaluation Framework for Physical Recursive-Self-Improvement},
    pdfauthor={Anonymous Authors},
    pdfkeywords={Recursive Self-Improvement, Physical Artificial Intelligence, Agentic Systems, Robot Learning},
    colorlinks=true,linkcolor=rqnavy,citecolor=rqnavy,urlcolor=rqnavy
}
\title{Physical RSI Gym: An Evaluation Framework for\\
       Physical Recursive-Self-Improvement}

\author{%
  \makebox[\dimexpr\textwidth- 2\tabcolsep\relax][c]{\bfseries
    Fan Yang$^{1}$,\quad Junsong Wu$^{1}$,\quad Yihui Cai$^{1}$,\quad Chenyang Fu$^{1}$,\quad  Ruiyuan Zhang$^{1,\dagger}$
  }\\[1.5pt]
  \bfseries Xianyang Liu$^{1,2}$,\quad  Ge Yan$^{1}$,\quad Qian Feng$^{2}$,\quad Xinyang Han$^{3}$,\quad Jiankai Sun$^{4}$\\[1.5pt]
  \bfseries Guanchu Wang$^{5}$,\quad Boyi Li$^{6}$,\quad  Tianyu Shi$^{7}$, \quad Zhenya Lin$^{8}$,\quad Guang Chen$^{9}$ \\  
   \bfseries    Weinan Zhang$^{1,5}$,\quad  Xia Hu$^{5}$,\quad Jun Wang$^{10}$,\quad Shangding Gu$^{1,3,5}$\thanks{This manuscript is under actively development. We appreciate any constructive
comments and suggestions corresponding to \href{mailto:shangding.gu@sjtu.edu.cn}{\texttt{shangding.gu@sjtu.edu.cn}}. $^{\dagger}$Intern at Shanghai Jiao Tong University. }\\[5pt]
  \normalfont\small $^{1}$Shanghai Jiao Tong University\quad $^{2}$Pegasus AI\quad $^{3}$UC Berkeley \quad $^{4}$Stanford University\\
  \normalfont\small $^{5}$Shanghai AI Lab \quad $^{6}$CUHK  \quad $^{7}$McGill University \quad $^{8}$Orphlux \quad $^{9}$Tongji University \quad $^{10}$UCL \\[3pt]
}

\begin{document}
\maketitle
\fancyhead[L]{\small Physical RSI Gym}
\setlength{\abovedisplayskip}{6pt plus 2pt minus 2pt}
\setlength{\belowdisplayskip}{6pt plus 2pt minus 2pt}

\begin{abstract}
Recent advances in physical recursive self-improvement (RSI) have demonstrated the potential of robot-use agent (RUA) to improve autonomously through physical interaction. However, systematic evaluation remains challenging because existing methods typically rely on their own frameworks. Moreover, prior evaluations primarily focus on task performance, overlooking how agents improve and whether prior experience facilitates further improvement. In this paper, we introduce \ourgym{}, a unified framework that decouples physical RSI methods from their supporting infrastructure. This decoupling enables us to integrate seven physical RSI methods and three robotic benchmarks into \ourgym{} while preserving each method's native execution and self-improvement logic. We further establish a unified evaluation protocol to characterize the gain, sustainability, and instability of self-improvement. Across tasks, we evaluate capability retention and distinguish the effects of prior experience on initial performance and subsequent improvement. Our empirical study reveals that agents with similar improvement gains differ substantially in sustaining further progress. Moreover, 66.7\% of multi-update trajectories experience performance regressions. Across tasks, forgetting is 2.6 times as prevalent as overfitting. In 83.0\% of cases with positive capability transfer, the initial advantage shrinks during target-task adaptation. These findings highlight the gap between task-specific improvement and continual capability accumulation in physical RSI. Code is available at \url{https://github.com/SAIL-Research-Lab/RSI-Gym}

\end{abstract}

\section{Introduction}
\label{sec:intro}

Building intelligent systems that can autonomously improve themselves has been a longstanding ambition of artificial intelligence~\citep{mccarthy1955proposal, good1966speculations,schmidhuber1997shifting,schmidhuber2003goedel}. Recent advances in recursive self-improvement (RSI) have brought this vision closer to practice through iterative cycles of autonomous self-modification and empirical validation, where each improved system can contribute to its own further improvement~\citep{zelikman2024self, zhang2025darwin,wang2025huxley}. This paradigm is now extending to the physical world~\citep{luo2026toward,zhou2026improvesrobotphysicalrecursive}, where robot-use agent (RUA) leverage physical interaction to diagnose failures, refine executable programs~\citep{lu2026aspire,wang2026harnesspai}, accumulate reusable skills and memories~\citep{song2026embodiedrsi,gu2026embodievo}, and improve policy learning algorithms~\citep{xiao2026enpire}. As these approaches emerge, understanding how effectively and consistently robotic agents improve themselves within and across tasks has become an increasingly important research question.

Previous research has built important foundations for the development and evaluation of self-improving robotic agents. Existing RUA frameworks facilitate autonomous task execution through unified abstractions for robot interaction, task planning, and skill execution~\citep{tan2025roboos,zhou2026holoagent,yuan2026democratizing}. More recent efforts have extended these frameworks to support agent evolution through experience reuse and feedback-driven software revision~\citep{guo2026roboagentlab}. In parallel, existing studies have begun to characterize self-improvement through improvement trajectories~\citep{li2026where,zhang2026e2rua,xu2026reweave} and cross-task generalization~\citep{zhang2026r2si,liu2026robota}.  RoboRSIBench~\citep{hu2026roborsibench} further introduces a hierarchy of robotic tasks to evaluate cross-task skill transfer.

However, systematically evaluating physical RSI methods remains challenging for two reasons. First, although existing RUA frameworks offer unified abstractions, they typically prescribe how agent components are organized and interact. Adapting heterogeneous RSI methods to these abstractions can incur substantial engineering overhead and potentially alter the specific mechanisms. Second, existing evaluations provide an incomplete picture of continued self-improvement. Agents achieving similar performance gains may differ substantially in their ability to sustain further progress and avoid regressions. Across tasks, successful generalization does not guarantee resistance to forgetting. Moreover, existing zero-shot evaluations reveal whether prior experience improves initial performance on a new task, but leave open whether it also facilitates subsequent self-improvement.

\begin{figure*}[t]
    \centering
    \includegraphics[width=0.94\linewidth]{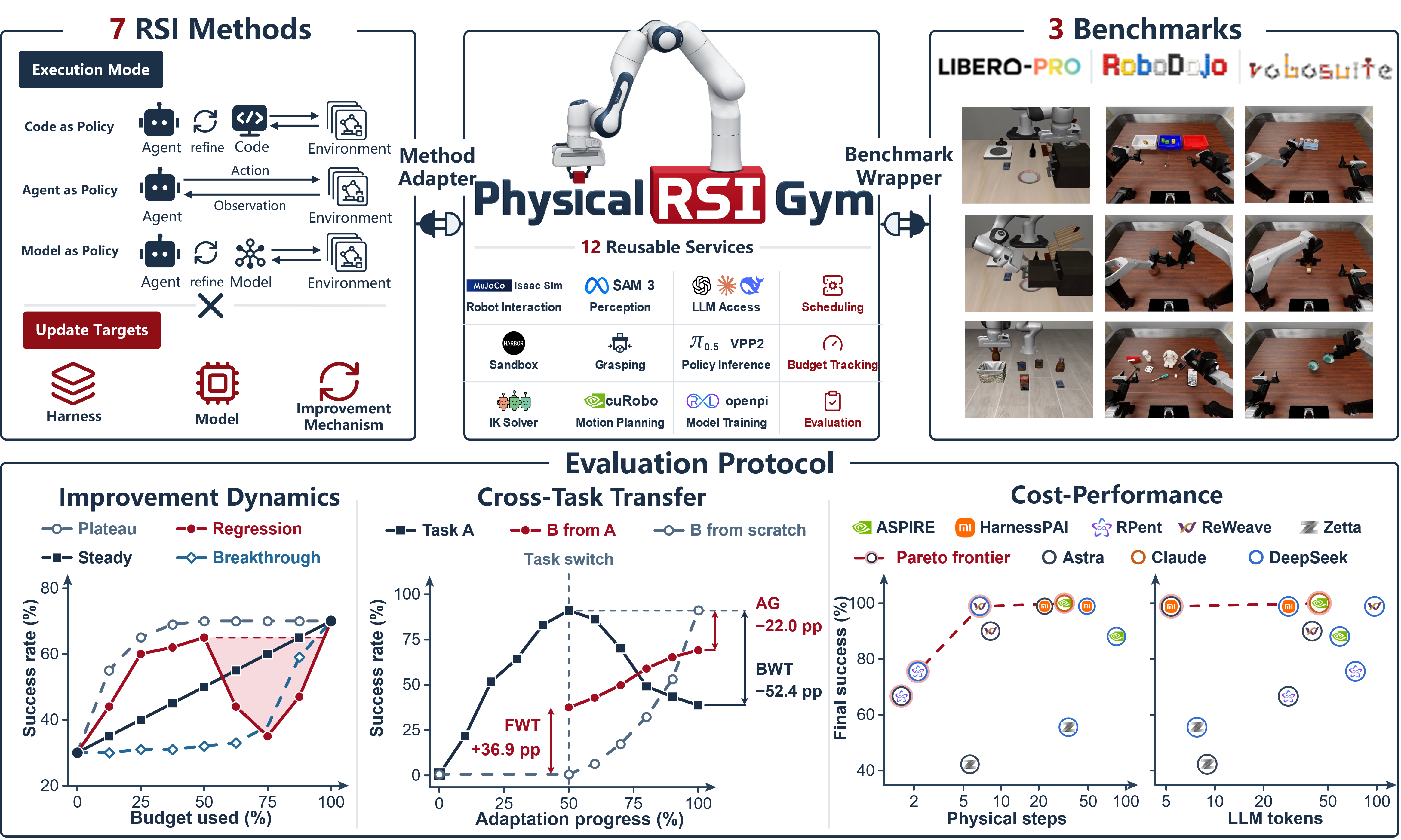}
    \caption[Overview of \ourgym{}]{Overview of \ourgym{}.
\textbf{Top:} \ourgym{} integrates seven physical RSI methods, twelve reusable services, and three robotic benchmarks. Method adapters and benchmark wrappers decouple method-specific workflows from the underlying infrastructure while preserving native execution and self-improvement logic.
\textbf{Bottom:} Our evaluation protocol characterizes improvement dynamics beyond initial and final success rates, distinguishes capability transfer from improvement transfer, and measures forgetting across tasks. We further examine cost--performance trade-offs in terms of physical interaction steps and LLM token consumption.\protect\footnotemark}
    \label{fig:overview}
\end{figure*}
\footnotetext{FWT, AG, and BWT are means over eight LIBERO-PRO directions for ASPIRE with DeepSeek-V4.1-Flash (Table~\ref{tab:transfer_main}).}

In this paper, we introduce \ourgym{} (Fig.~\ref{fig:overview}), a unified and extensible framework for systematically evaluating physical RSI methods. Inspired by the the Everything as a Service (EaaS) paradigm, \ourgym{} decouples algorithm implementations from supporting infrastructure through twelve reusable services covering robot interaction, model training and inference, LLM access, and resource management. Modular method adapters and benchmark wrappers enable heterogeneous RSI methods to operate across robotic benchmarks while preserving their native execution and self-improvement logic. Furthermore, integrated resource accounting, version snapshotting, and independent evaluation enable consistent tracking of agent capabilities throughout self-improvement. Currently, \ourgym{} integrates seven physical RSI methods and three robotic benchmarks.

Building on this framework, we establish a unified evaluation protocol to characterize agents' capacity for continued self-improvement within and across tasks. At the single-task level, we track successive agent versions to characterize \textbf{improvement dynamics} along three complementary dimensions: gain, sustainability, and instability. At the cross-task level, we investigate whether prior experience improves zero-shot performance (\textbf{capability transfer}) and facilitates subsequent improvement (\textbf{improvement transfer}). We further evaluate transfer in both directions and revisit previously learned tasks to assess forgetting.

Our empirical study reveals three key findings. 
First, identical initial and final performance can mask substantial differences in improvement dynamics. Among runs on the same task with identical initial and final success rates, improvement sustainability (IS) scores differ by 2.5-fold on average and up to 4.9-fold.
Second, forgetting is 2.6 times as frequent as task-specific overfitting among transfers with source-task improvement. Among transfer experiments exhibiting forgetting, 67.7\% lose at least half of the performance gains previously achieved on the source task. Third, when we pool the two benchmarks, the initial advantage shrinks during adaptation in 83.0\% of directions with positive forward transfer. Only 5.8\% of all directions exhibit both positive capability transfer and positive improvement transfer. We further investigate how task order affects capability accumulation and how execution modes shape resource efficiency, capability acquisition, and forgetting.

\paragraph{Main Contributions.} In summary, we make the following three contributions:
\begin{itemize}
    \item We introduce \ourgym{}, a unified and extensible framework integrating seven physical RSI methods, three robotic benchmarks, and twelve reusable services while preserving each method's native execution and self-improvement logic (Section~\ref{sec:framework}).

    \item We establish a comprehensive evaluation protocol that characterizes the gain, sustainability, and instability of self-improvement within tasks and disentangles capability transfer from improvement transfer across tasks (Section~\ref{sec:evaluation}).

    \item We conduct a large-scale empirical study of physical RSI with over \$20{,}000 USD API credits and 5{,}500 A6000 GPU-hours , revealing the gap between task-specific improvement and continual capability accumulation (Sections~\ref{sec:experiment} and~\ref{sec:analysis}).
    
\end{itemize}
\section{Related Work}
\label{sec:related_work}

\begin{table*}[t]
\centering
\caption{Comparison of physical RSI frameworks and evaluation protocols.}
\label{tab:physical-rsi-comparison}
\footnotesize
\setlength{\tabcolsep}{3pt}
\renewcommand{\arraystretch}{1.06}
\newcommand{\cmpcell}[1]{\begin{tabular}{@{}c@{}}#1\end{tabular}}
\newcommand{\cmpwork}[2]{\begin{tabular}{@{}l@{}}#1\\
  \scriptsize\citep{#2}\end{tabular}}

\resizebox{\textwidth}{!}{%
\begin{tabular}{@{}l*{9}{c}@{}}
\toprule
& & \multicolumn{4}{c}{\textbf{Framework}}
  & \multicolumn{4}{c}{\textbf{Evaluation Protocol}} \\
\cmidrule(lr){3-6}\cmidrule(lr){7-10}
Work & \cmpcell{Scope}
& \cmpcell{\#\\Methods} & \cmpcell{\#\\Benchmarks}
& \cmpcell{Method\\Extensibility} & \cmpcell{Benchmark\\Extensibility}
& \cmpcell{Improvement\\Dynamics}
& \cmpcell{Forward\\Transfer} & \cmpcell{Backward\\Transfer}
& \cmpcell{Improvement\\Transfer} \\
\midrule
\cmpwork{CaP-X}{fu2026capx} & \cmpcell{Robot Agent\\Benchmark}
& -- & 3 & \LEFTcircle & \CIRCLE
& \Circle & \Circle & \Circle & \Circle \\
\addlinespace[2pt]
\cmpwork{CodeActionBench}{lyu2026codeactionbench} & \cmpcell{Robot Agent\\Benchmark}
& -- & 1 & \LEFTcircle & \LEFTcircle
& \Circle & \Circle & \Circle & \Circle \\
\addlinespace[2pt]
\cmpwork{EmbodiedSWE}{shen2026embodiedswe} & \cmpcell{Robot Agent\\Benchmark}
& -- & 1 & \LEFTcircle & \LEFTcircle
& \LEFTcircle & \Circle & \Circle & \LEFTcircle \\
\addlinespace[2pt]
\cmpwork{RobotAgentBench}{mao2026robotagentbench} & \cmpcell{Robot Agent\\Benchmark}
& 1 & 1 & \LEFTcircle & \Circle
& \LEFTcircle & \Circle & \Circle & \Circle \\
\addlinespace[2pt]
\cmpwork{Robot Daily Exam}{deng2026robotdailyexam} & \cmpcell{RSI Benchmark}
& 1 & 1 & \Circle & \Circle
& \LEFTcircle & \Circle & \Circle & \Circle \\
\addlinespace[2pt]
\cmpwork{EmbodiedCLBench}{huang2026embodiedclbench} & \cmpcell{RSI Benchmark}
& 2 & 1 & \LEFTcircle & \Circle
& \LEFTcircle & \CIRCLE & \Circle & \Circle \\
\addlinespace[2pt]
\cmpwork{PhysRSI-eval}{li2026where} & \cmpcell{RSI Benchmark}
& 1 & 1 & \Circle & \Circle
& \LEFTcircle & \Circle & \Circle & \LEFTcircle \\
\addlinespace[2pt]
\cmpwork{e$^{2}$RUA}{zhang2026e2rua} & \cmpcell{Robot Agent\\Benchmark}
& 1 & 1 & \Circle & \Circle
& \LEFTcircle & \CIRCLE & \Circle & \Circle \\
\addlinespace[2pt]
\cmpwork{ReWeave}{xu2026reweave} & \cmpcell{RSI Method}
& 1 & 2 & \Circle & \LEFTcircle
& \LEFTcircle & \CIRCLE & \LEFTcircle & \LEFTcircle \\
\addlinespace[2pt]
\cmpwork{SEAR}{wang2026sear} & \cmpcell{RSI Evaluation \\ Framework}
& 2 & 5 & \CIRCLE & \CIRCLE
& \LEFTcircle & \LEFTcircle & \Circle & \LEFTcircle \\
\addlinespace[2pt]
\cmpwork{RoboRSIBench}{hu2026roborsibench} & \cmpcell{RSI Benchmark}
& 2 & 1 & \CIRCLE & \Circle
& \LEFTcircle & \CIRCLE & \Circle & \Circle \\
\addlinespace[2pt]
\cmpwork{RUA-Arena}{zhang2026ruaarena} & \cmpcell{RSI Benchmark}
& 6 & 1 & \CIRCLE & \Circle
& \LEFTcircle & \LEFTcircle & \Circle & \Circle \\
\midrule
\cmpcell{\ourgym{}\\\textbf{(Ours)}}
& \cmpcell{\textbf{Unified Evaluation}\\\textbf{Framework \& Protocol}}
& \textbf{7} & \textbf{3} & \CIRCLE & \CIRCLE
& \CIRCLE & \CIRCLE & \CIRCLE & \CIRCLE \\
\bottomrule
\end{tabular}}

\par\smallskip
\scriptsize
\CIRCLE~Full support \quad
\LEFTcircle~Partial support \quad
\Circle~Not demonstrated \quad
--~Not applicable
\end{table*}

\paragraph{Recursive Self-Improvement in Robotics.}
Research on recursive self-improvement (RSI) examines how systems can revise their own code~\citep{schmidhuber2003goedel,zhang2025darwin} and modify the procedures that generate future revisions~\citep{zelikman2024self,zhang2026hyperagents}.
In robotics, agents use feedback from physical interaction to refine programs and skills~\citep{lu2026aspire,wang2026harnesspai,wen2026roborsi}, revise execution harnesses and task representations~\citep{xu2026reweave}, or change how they generate training data and learn policies~\citep{zhu2026agentic,xiao2026enpire}.
Immediate gains in task performance alone provide limited evidence that an agent has become better at improving itself~\citep{luo2026toward,zhou2026improvesrobotphysicalrecursive,han2026recursive}.

\paragraph{Robot-Use Agent Frameworks.}
Comparing self-improving agents requires preserving the workflows they can modify.
Robot-use agent (RUA) frameworks provide common interfaces for perception, planning, and execution~\citep{tan2025roboos,zhou2026holoagent,yuan2026democratizing}.
RoboAgentLab~\citep{guo2026roboagentlab} also supports experience reuse and feedback-driven software revision.
While shared interfaces facilitate integration, imposing a common execution loop can alter the behavior under evaluation.
RoboRSIBench~\citep{hu2026roborsibench} uses lightweight adapters to preserve native workflows and evaluate saved experience in isolation.
At the infrastructure level, RoboVerse~\citep{geng2025roboverse} supports robot learning across simulators and embodiments, while RSIGym~\citep{meng2026rsigym} exposes research tools as services.
In \ourgym{}, adapters preserve each method's execution and improvement logic while shared services handle robot interaction, training, inference, and resource accounting.

\paragraph{Evaluating Physical Self-Improvement.}
PhysRSI-eval~\citep{li2026where} examines whether early progress predicts later gains under a fixed interaction budget.
e$^{2}$RUA~\citep{zhang2026e2rua} links capability diagnostics to execution outcomes, while SEAR~\citep{wang2026sear} separates the benefits of retained experience from those of repeated attempts and additional computation.
Across tasks, RoboRSIBench~\citep{hu2026roborsibench} evaluates skill transfer along a task dependency graph, and RUA-Arena~\citep{zhang2026ruaarena} tests frozen harnesses under distribution shifts after practice.
An agent with prior experience may initially outperform its counterpart on a new task yet gain less from subsequent interaction.
Robota-RSI~\citep{liu2026robota} finds that different harness initializations can yield similar starting scores yet substantially different gains during adaptation.
ReWeave~\citep{xu2026reweave} checks whether adaptation degrades performance on earlier tasks.

Systematic comparisons that jointly assess improvement dynamics, adaptation, and forgetting across heterogeneous methods remain limited.
Within each task, \ourgym{} tracks the magnitude, sustainability, and stability of improvement across versions.
Building on studies of transfer and forgetting in continual robot learning~\citep{wolczyk2021continual,liu2023libero}, we evaluate each task pair in both directions.
For each direction, two versions of the same agent adapt to the target task under a common evaluation protocol. Only one has prior experience on the source task.
We decompose the final performance gap into the initial gap and the difference in gains during adaptation.
We then retest the experienced agent on the source task to measure retention.
Table~\ref{tab:physical-rsi-comparison} summarizes representative frameworks and evaluation protocols.

\section{Physical RSI Gym}
\label{sec:framework}
\ourgym{} is a unified and extensible framework for developing, executing, and evaluating physical RSI methods across robotic benchmarks. As illustrated in Fig.~\ref{fig:overview}, \ourgym{} decouples method-specific execution and self-improvement logic from robotic environments and supporting infrastructure through standardized interfaces and reusable services. This design preserves the native workflows of individual methods while enabling large-scale, controlled, and reproducible experiments. Currently, \ourgym{} integrates seven representative physical RSI methods and supports three robotic benchmarks, including LIBERO-PRO~\citep{zhou2025liberopro}, RoboDojo~\citep{chen2026robodojo}, and robosuite~\citep{zhu2020robosuite}.

\subsection{Problem Formulation}
\label{sec:framework_formulation}

Starting from an initial system $S_0$, a physical RSI method uses feedback from the environment $\mathcal{E}_t$ to improve performance on a robotic task $t$ within a resource budget $B$.

\paragraph{System Definition.}
Following \citet{zhou2026improvesrobotphysicalrecursive}, we distinguish the task-execution system from its improvement procedure. We represent the system at version $k$ as
\begin{equation}
    S_k = (M_k, H_k, I_k),
\end{equation}
where $M_k$ comprises the models used for perception, reasoning, or action generation, and $H_k$ is the harness that coordinates them through programs, prompts, skills, tools, and persistent memory. The pair $(M_k,H_k)$ constitutes the task-execution system. The improvement procedure $I_k$ proposes, validates, and selects changes to the system.

\paragraph{Task Execution.}
Executing $S_k$ on task $t$ produces a trajectory of observations, actions, and feedback,
\begin{equation}
    \tau \sim \operatorname{Execute}(S_k, \mathcal{E}_t).
\end{equation}
Based on SEAR~\citep{wang2026sear}, we distinguish three execution modes. In \emph{Code as Policy} (CaP), a generated program controls the robot. In \emph{Agent as Policy} (AaP), an agent interprets observations and selects actions or tools throughout the episode. In \emph{Model as Policy} (MaP), a learned policy maps observations and task instructions to robot actions. These modes can be combined within an episode.

\paragraph{Self-Improvement.}
Given the accumulated experience $\mathcal{D}_k$, including interaction trajectories and validation feedback, the improvement procedure $I_k$ generates a new system version
\begin{equation}
    S_{k+1} \sim I_k(S_k, \mathcal{D}_k).
\end{equation}

We distinguish three types of updates according to their targets. \emph{Harness updates} modify executable programs, prompts, skills, tools, or memory ($H_k$). \emph{Model updates} refine the models ($M_k$) through training or fine-tuning. \emph{Improvement mechanism updates} modify the improvement procedure itself ($I_k$), such as its search strategies, verification mechanisms, or update rules. Since components such as memory and tools may serve both task execution and self-improvement, harness updates can implicitly modify the improvement mechanism itself~\citep{han2026recursive,che2026resight, yu2026selfimprovementmemory}.

As summarized in Table~\ref{tab:methods}, the seven physical RSI methods integrated into \ourgym{} exhibit diverse execution modes and update targets, requiring different artifacts to be preserved for independent evaluation. Such diversity imposes heterogeneous requirements on robot interaction, model training, tool use, and state management, motivating the modular architecture described below.

\begin{table*}[t]
    \centering
    \caption{The seven physical RSI methods integrated into \ourgym{}.
    $H$ and $M$ denote harness and model updates, respectively.
    LLM Family refers to the primary LLM families used in the original simulation studies.}
    \label{tab:methods}
    \footnotesize
    \setlength{\tabcolsep}{2.2pt}
    \renewcommand{\arraystretch}{1.16}
    \resizebox{\textwidth}{!}{%
    \begin{tabular}{@{}lcllccc@{}}
        \toprule
        \multirow{2}{*}[-2pt]{\textbf{Method}} &
        \multirow{2}{*}[-2pt]{\shortstack{\textbf{Execution}\\\textbf{Mode}}} &
        \multirow{2}{*}[-2pt]{\textbf{Update Targets}} &
        \multirow{2}{*}[-2pt]{\textbf{Evaluation Snapshot}} &
        \multirow{2}{*}[-2pt]{\shortstack{\textbf{LLM}\\\textbf{Family}}} &
        \multicolumn{2}{c@{}}{\textbf{Supported Benchmarks}} \\
        \cmidrule(l){6-7}
        & & & & & \textbf{LIBERO-PRO} & \textbf{RoboDojo} \\
        \midrule

        ASPIRE~\citep{lu2026aspire}
        & CaP
        & $H\,\cdot$ Programs, skills
        & Executable program
        & Claude
        & $\checkmark$ & $\checkmark$ \\

        HarnessPAI~\citep{wang2026harnesspai}
        & CaP
        & $H\,\cdot$ Code and skill memory
        & Code package
        & GPT
        & $\checkmark$ & $\checkmark$ \\

        \addlinespace[2pt]

        EmbodiedEvo~\citep{li2026embodiedevo}
        & AaP
        & $H\,\cdot$ Skills, lessons
        & Skills and lessons
        & GPT
        & - & $\checkmark$ \\

        RPent~\citep{zhang2026harnessvla}
        & AaP
        & $H\,\cdot$ Persistent memory
        & Strategy memory
        & GPT, Claude
        & $\checkmark$ & $\checkmark$ \\

        ReWeave~\citep{xu2026reweave}
        & AaP
        & $H\,\cdot$ Context, workflows
        & Harness bundle
        & GPT
        & $\checkmark$ & $\checkmark$ \\

        \addlinespace[2pt]

        Zetta~\citep{ding2026zetta}
        & AaP + MaP
        & $H\,\cdot$ Critics, recovery skills
        & Critic--recovery bundle
        & GPT
        & $\checkmark$ & - \\

        ESI~\citep{cai2026esiembodiedselfimprovement}
        & AaP + MaP
        & $M\,\cdot$ VLA parameters
        & Policy checkpoint
        & GPT
        & - & $\checkmark$ \\
        \bottomrule
    \end{tabular}}
\end{table*}

\subsection{System Architecture}
\label{sec:framework_architecture}

\begin{figure*}[!t]
    \centering
    \includegraphics[width=0.88\textwidth]{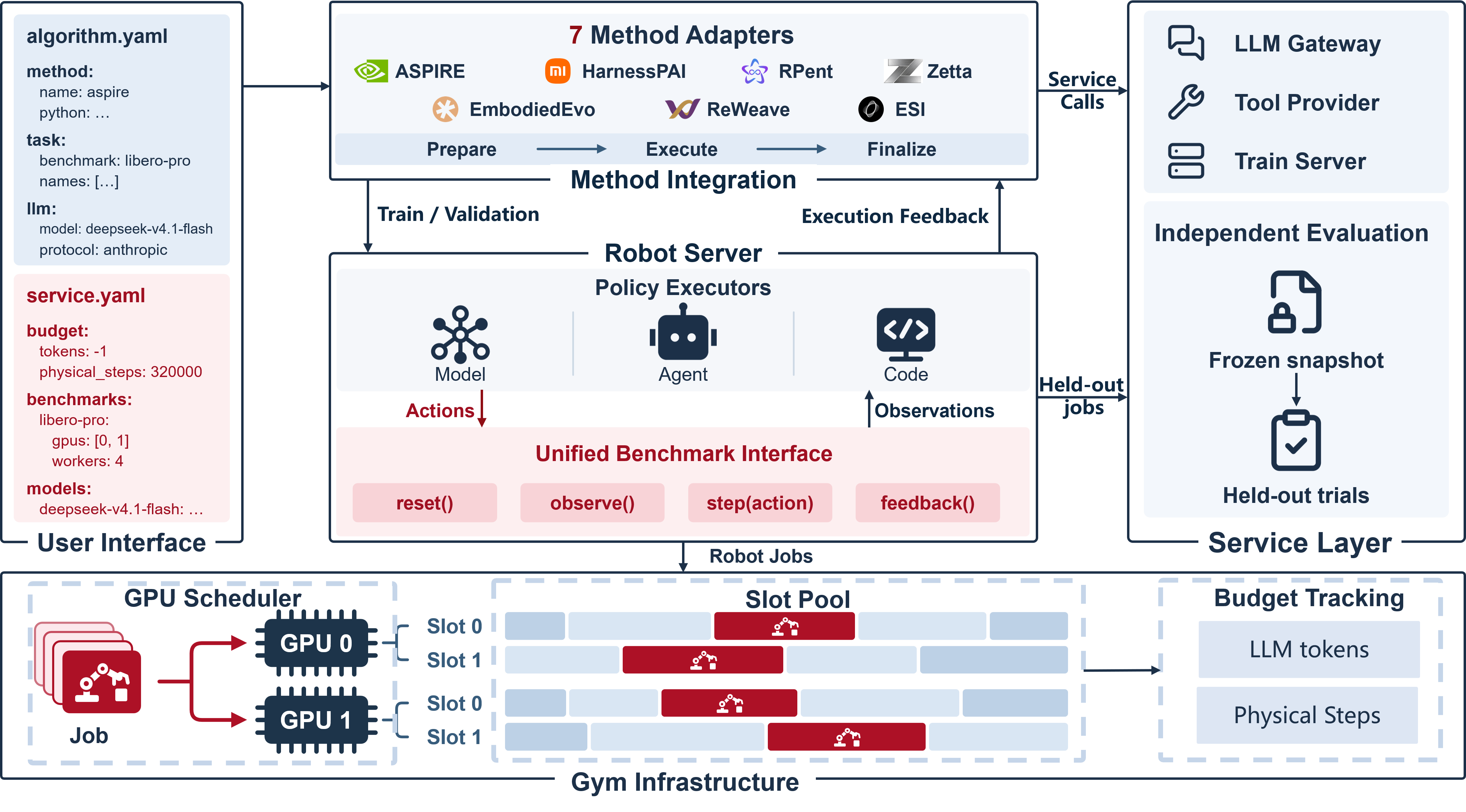}
    \caption{System architecture of \ourgym{}.
    The Method Adapter connects native RSI workflows to shared services
    and the Robot Server, where the Policy Executor interacts with each
    environment through a Benchmark Wrapper.
    The Job Manager dispatches parallel trials to prewarmed workers,
    and the Budget Tracker records robot steps and LLM tokens.}
    \label{fig:framework}
\end{figure*}

Three principles guide the design of \ourgym{}. (1) \textbf{Workflow Preservation.} Our gym standardizes the interfaces through which RSI methods access shared services while allowing each method to retain its native logic. (2) \textbf{Infrastructure Decoupling.} Our gym provides reusable robotic and computational services to accommodate diverse execution modes and update targets. (3) \textbf{Evaluation of Evolving Systems.} Our gym tracks successive system versions and their resource consumption to independently evaluate how capabilities evolve throughout self-improvement.

\paragraph{Everything as a Service.}
Following the Everything as a Service (EaaS) design of RSIGym~\citep{meng2026rsigym}, \ourgym{} exposes twelve services through common interfaces (Table~\ref{tab:services}). Methods invoke robotic and model services as their workflows require. For instance, a program can request a grasp pose and a motion plan without deploying its own grasp estimator or motion planner. The platform manages the service backends, schedules jobs, tracks resource use, and evaluates submitted candidates.

\begin{table*}[t]
    \centering
    \caption{The 12 reusable services provided by \ourgym{}, their interfaces, and representative backends.}
    \label{tab:services}
    \footnotesize
    \setlength{\tabcolsep}{4pt}
    \renewcommand{\arraystretch}{1.05}
    \begin{tabularx}{\textwidth}{@{}lll>{\raggedright\arraybackslash}X@{}}
        \toprule
        \textbf{Service} & \textbf{Input} & \textbf{Output} & \textbf{Backend} \\
        \midrule
        Robot Interaction & Actions & Observations, feedback & MuJoCo~\citep{todorov2012mujoco}, Isaac Sim~\citep{nvidiaisaacsim} \\
        Perception & Images, prompts & Segmentation masks & SAM 3~\citep{carion2025sam3} \\
        Grasping & Point clouds, masks & Grasp poses & Contact-GraspNet~\citep{sundermeyer2021contact} \\
        IK Solver & Target poses & Joint configurations & PyRoki~\citep{kim2025pyroki} \\
        Motion Planning & Start and goal states & Motion trajectories & cuRobo~\citep{sundaralingam2023curobo} \\
        \midrule
        LLM Access & Messages & Responses, tool calls & OpenAI, Anthropic, DeepSeek \\
        Policy Inference & Observations, instructions & Action chunks & $\pi_{0.5}$~\citep{physical2025pi05}, VPP2~\citep{guo2026vpp2} \\
        Model Training & Dataset, configuration & Model checkpoints & RLinf~\citep{yu2025rlinf}, OpenPI~\citep{openpi} \\
        \midrule
        Sandbox & Code, workspace & Logs, artifacts & Harbor~\citep{Harbor_Framework} \\
        Scheduling & Job requests & Job IDs & \ourgym{} \\
        Budget Tracking & Usage queries & Remaining budget & \ourgym{} \\
        Evaluation & Candidate, run settings & Candidate ID & \ourgym{} \\
        \bottomrule
    \end{tabularx}
\end{table*}

\paragraph{Three Core Abstractions.}
As illustrated in Fig.~\ref{fig:framework}, \ourgym{} decouples RSI methods from robotic environments through three abstractions. The \emph{Method Adapter} connects each method's native workflow to shared services and translates execution requests into a unified format for the Robot Server. The \emph{Policy Executor} executes the policy according to its execution mode and interacts with the environment through a \emph{Benchmark Wrapper}. The wrapper standardizes observation and action interfaces while preserving benchmark-specific task definitions and success criteria. This design enables independent integration of new methods and benchmarks.

\paragraph{Scalable Gym Infrastructure.}
Large-scale physical RSI experiments require repeated robot interactions and evaluation of successive system versions, making simulator initialization and rollout execution major sources of computational overhead. Inspired by Z-Infra in Zetta~\citep{ding2026zetta}, \ourgym{} maintains a pool of persistent simulation slots across GPUs. Each slot hosts a prewarmed simulation worker that can be reused across successive jobs, amortizing simulator startup costs. As Fig.~\ref{fig:framework}, the \emph{Job Manager} coordinates practice and evaluation jobs, while the \emph{GPU Scheduler} dynamically assigns available slots to independent trials, enabling scalable experiments across tasks.

\paragraph{Versioning and Evaluation.}
To track how agent capabilities evolve throughout self-improvement, \ourgym{} saves snapshots of the update targets for each submitted version. Each snapshot is restored in a fresh session to eliminate the influence of accumulated conversational context. And Evaluation is conducted on a held-out task set to prevent information leakage during self-improvement. These snapshots can also serve as starting points for further improvement on new tasks, enabling systematic evaluation of cross-task transfer.

\section{Evaluation Protocol}
\label{sec:evaluation}

A central question in physical RSI is whether agents can continuously improve through interaction with the physical world. To investigate this question, we establish a unified evaluation protocol addressing three research questions.

\researchquestion{1}{What do initial and final task performance fail to reveal about self-improvement?}
\noindent Comparing zero-shot and final performance reveals how much an agent improves but provides limited insight into how these improvements unfold~\citep{li2026where,han2026recursive}. As illustrated in Fig.~\ref{fig:overview}, identical initial and final performance can mask substantially different improvement trajectories. These trajectories may also shed light on how an agent's ability to improve evolves over time.

\researchquestion{2}{Does self-improvement come with overfitting and forgetting?}
\noindent Repeated self-modifications on a particular task may lead agents to overfit to task-specific conditions, limiting the generalizability of acquired capabilities. Furthermore, adapting to new tasks may compromise previously acquired capabilities.

\researchquestion{3}{Do capability transfer and improvement transfer co-occur?}
\noindent Prior experience may benefit agents on new tasks in two ways. Agents may directly reuse acquired capabilities to improve zero-shot performance (\emph{capability transfer}) or leverage past experience to facilitate subsequent self-improvement (\emph{improvement transfer})~\citep{taylor2009transfer,liu2026robota}. Even when prior experience offers little immediate benefit, it may help agents diagnose failures and identify effective modifications more efficiently.

\begin{figure}[t]
    \centering
    \includegraphics[width=0.60\linewidth]{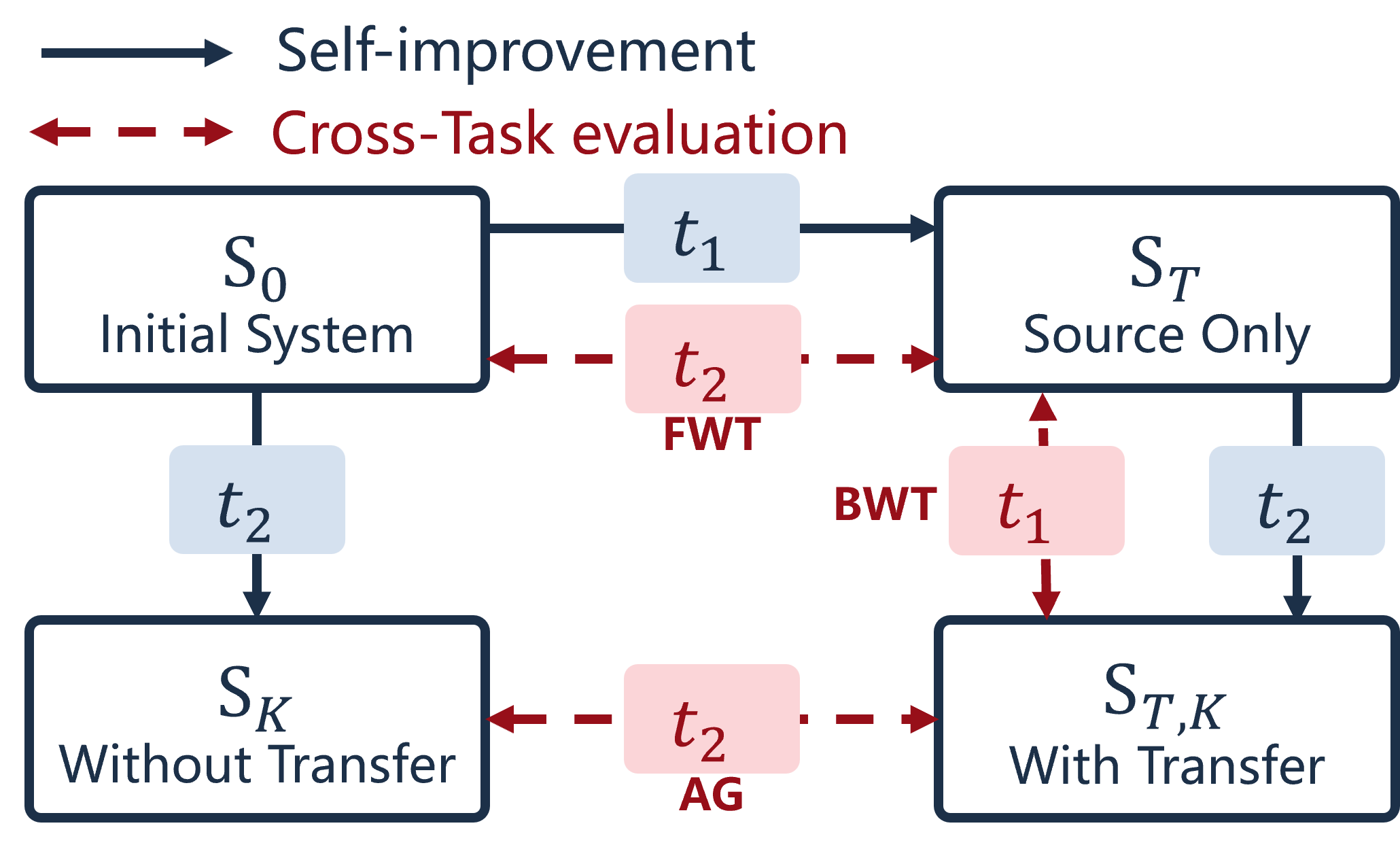}
    \caption{Cross-task evaluation protocol illustrated for $t_1 \rightarrow t_2$. Solid arrows indicate self-improvement on the corresponding tasks, while dashed arrows indicate performance comparisons for forward transfer (FWT), adaptive gain (AG), and backward transfer (BWT).}
    \label{fig:cross_task_setting}
\end{figure}

\subsection{Evaluation Settings}
\label{sec:settings}
We consider two evaluation settings: single-task improvement (RQ1) and cross-task transfer (RQ2 and RQ3). For each trajectory, $B=b_K$ counts the robot interaction steps through the final submission. We track LLM token consumption separately. For each task, agents use the training set to gather feedback and may use the validation set to verify proposed updates. We evaluate submitted versions independently on a held-out test set. Let \(P_{S_k,t}\) denote the success rate of version \(S_k\) on task \(t\).

\paragraph{Single-Task Setting.}
The zero-shot score on task $t$ measures the performance of the initial system $S_0$ before any updates. During self-improvement, \ourgym{} automatically evaluates newly generated code or code packages for Code-as-Policy methods, while Agent-as-Policy methods submit updated versions through a \texttt{propose} MCP tool. Validation also triggers independent evaluation of the corresponding version. This yields an improvement trajectory $\{P_{S_k,t}\}_{k=0}^{K}$, where $K$ denotes the number of updated versions evaluated within the budget.

\paragraph{Cross-Task Setting.}
As illustrated in Fig.~\ref{fig:cross_task_setting}, we construct task pairs $(t_1,t_2)$ that share underlying skills and evaluate bidirectional transfer within each pair. This allows us to examine task order effects and distinguish genuine skill transfer from differences in task difficulty. Taking $t_1 \rightarrow t_2$ as an example, an agent starts from $S_0$, improves on $t_1$ to obtain $S_T$, and continues improving on $t_2$ to obtain $S_{T,K}$. To isolate the benefits of prior experience, we also run the agent on $t_2$ directly from $S_0$, yielding $S_K$. We evaluate $S_T$ and $S_{T,K}$ on both tasks to assess capability transfer \mbox{and forgetting.}

\subsection{Evaluation Metrics}
\label{sec:metrics}

\paragraph{Single-Task Improvement Dynamics.} To address RQ1, we characterize self-improvement along three complementary dimensions: gain, sustainability, and instability. For a fixed task $t$, we write $P_k=P_{S_k,t}$. Let $Q_k=\max_{0\leq j\leq k}P_j$ denote the best performance achieved up to version $k$ and $b_k$ the cumulative budget consumed when $S_k$ is submitted. Accordingly, $P(b)$ and $Q(b)$ denote the latest and best performance achieved by budget $b$, respectively.

\textbf{Improvement Gain (IG).} Let $G(u,v)$ denote the fraction of the remaining performance gap closed by extending the budget from $u$ to $v$~\citep{ursekar2026harnessopt}. IG measures this gain over the entire budget.
\begin{equation}
    \label{eq:ig}
    \begin{aligned}
G(u,v)&=
\begin{cases}
\dfrac{Q(v)-Q(u)}{1-Q(u)},&Q(u)<1,\\
0,&Q(u)=1.
\end{cases}
,\\
        \mathrm{IG}&=G(0,B)=\frac{Q_K-P_0}{1-P_0}.
    \end{aligned}
\end{equation}
We set $G(u,v)=0$ when $Q(u)=1$, since no further improvement is possible. Trajectories with $P_0=1$ are excluded from IG and IS calculations.

\textbf{Improvement Sustainability (IS).} IS quantifies the extent to which continued resource investment translates into further performance gains. Given a budget extension from $u$ to $v>u$, we characterize improvement sustainability through two complementary aspects: the likelihood of surpassing the previously achieved best performance and the relative magnitude of the resulting gain. Specifically, we independently sample two budget positions from $\mathcal{U}(0,B)$ and define IS as the expected ratio of the interval gain to the overall gain.

Let $\tau_1,\ldots,\tau_m$ denote the budget positions at which $Q(b)$ increases, with $\tau_0=0$ and $\tau_{m+1}=B$. Since $Q(b)$ is constant over each interval $[\tau_i,\tau_{i+1})$, we have
\begin{equation}
    \label{eq:is}
    \begin{aligned}
        \mathrm{IS}
        &=\mathbb{E}_{U,V}\left[
        \frac{G(U,V)}{G(0,B)}
        \right] \\
        &=\frac{2}{B^2\mathrm{IG}}\int_0^B\int_u^B
        G(u,v)\,\mathrm{d}v\,\mathrm{d}u \\
        &=\frac{2}{B^2\mathrm{IG}}\sum_{0\leq i<j\leq m}
        \Delta\tau_i\Delta\tau_j G(\tau_i,\tau_j),
    \end{aligned}
\end{equation}
where $\Delta\tau_i=\tau_{i+1}-\tau_i$. We set IS to zero when $\mathrm{IG}=0$.

\Needspace{3\baselineskip}
\textbf{Evolution Instability (EI).}
While IG and IS capture improvements in the best performance achieved so far, they overlook regressions introduced by subsequent self-modifications. We quantify the severity of a regression by the gap between the current performance and the best performance achieved so far~\citep{chekhlov2005drawdown,chan2020measuring}.

Specifically, we weight the performance gap $Q_k-P_k$ observed at the end of each update by the budget $b_k-b_{k-1}$ consumed during that update. With $b_0=0$, we define
\begin{equation}
    \label{eq:ei}
    \mathrm{EI}
    = \frac{1}{B}\sum_{k=1}^{K}
    (b_k-b_{k-1})(Q_k-P_k).
\end{equation}

\begin{table*}[!t]
    \centering
    \caption{Single-task improvement on LIBERO-PRO and RoboDojo. Zero-shot, Final and Best are task averages of the initial, final and highest success rates. Parentheses show Final minus Zero-shot in percentage points. Tokens (M) averages recorded development tokens over tasks with cost data (Appendix~\ref{app:evaluation_details}).}
    \label{tab:single_main}
    \footnotesize
    \setlength{\tabcolsep}{4pt}
    \renewcommand{\arraystretch}{1.04}

    \definecolor{rsiBg}{HTML}{EDF3FA}
    \definecolor{rsiUp}{HTML}{13704D}
    \definecolor{rsiDown}{HTML}{B33A32}

    \newcommand{\rsiFinal}[2]{%
        \makebox[2.4em][r]{#1}\hspace{0.35em}%
        \makebox[3.4em][l]{%
            \scriptsize
            \ifdim#2pt<0pt\relax
                \color{rsiDown}%
            \else
                \color{rsiUp}%
            \fi
            $(#2)$%
        }%
    }

    \begin{tabularx}{\textwidth}{
        @{}llccc
        *{3}{>{\columncolor{rsiBg}\centering\arraybackslash}X}
        c@{}
    }
        \toprule
        \multirow{2}{*}{\textbf{Method}} &
        \multirow{2}{*}{\textbf{LLM}} &
        \multicolumn{3}{c}{\textbf{Task Success (\%)}$\uparrow$} &
        \multicolumn{3}{c}{
            \cellcolor{rsiBg}\textbf{Improvement Dynamics}
        } &
        \multirow{2}{*}{\textbf{Tokens (M)}} \\
        \cmidrule(lr){3-5}\cmidrule(lr){6-8}
        & & Zero-shot & Final ($\Delta$) & Best
        & IG$\uparrow$ & IS$\uparrow$ & EI$\downarrow$ & \\
        \midrule


        \rowcolor{black!5}[0pt][0pt]
        \multicolumn{9}{@{}l@{}}{
            \hspace{3pt}\textbf{LIBERO-PRO}
        } \\

        \multirow{2}{*}{ASPIRE}
            & Claude Opus~5.5 & 12.5 & \rsiFinal{\textbf{99.2}}{+86.7} & \textbf{99.2} & \underline{0.990} & 0.324 & 0.194 & 41.31 \\
            & DeepSeek-V4.1-Flash & 0.6 & \rsiFinal{91.1}{+90.5} & 95.8 & 0.958 & \underline{0.389} & 0.239 & 49.65 \\
        \addlinespace[1.5pt]

        \multirow{2}{*}{HarnessPAI}
            & GPT-6.2 Astra & 1.7 & \rsiFinal{\textbf{99.2}}{+97.5} & \textbf{99.2} & \textbf{0.992} & 0.223 & \textbf{0.000} & 4.69 \\
            & DeepSeek-V4.1-Flash & 0.0 & \rsiFinal{\textbf{99.2}}{+99.2} & \textbf{99.2} & \textbf{0.992} & 0.375 & 0.080 & 23.73 \\
        \addlinespace[1.5pt]

        \multirow{2}{*}{RPent}
            & GPT-6.2 Astra & 46.7 & \rsiFinal{75.0}{+28.3} & 75.8 & 0.528 & -- & -- & 5.45 \\
            & DeepSeek-V4.1-Flash & 44.2 & \rsiFinal{80.0}{+35.8} & 81.7 & 0.739 & -- & -- & 16.85 \\
        \addlinespace[1.5pt]

        \multirow{2}{*}{ReWeave}
            & GPT-6.2 Astra & 76.7 & \rsiFinal{92.5}{+15.8} & 95.8 & 0.732 & 0.293 & 0.083 & 26.75 \\
            & DeepSeek-V4.1-Flash & \textbf{80.8} & \rsiFinal{\textbf{99.2}}{+18.3} & \textbf{99.2} & 0.980 & \textbf{0.495} & \underline{0.006} & 73.54 \\
        \addlinespace[1.5pt]

        \multirow{2}{*}{Zetta}
            & GPT-6.2 Astra & 43.3 & \rsiFinal{44.2}{+0.8} & 44.2 & 0.033 & 0.085 & 0.007 & 9.22 \\
            & DeepSeek-V4.1-Flash & 55.0 & \rsiFinal{62.5}{+7.5} & 84.2 & 0.536 & 0.137 & 0.127 & 6.07 \\
        \midrule


        \rowcolor{black!5}[0pt][0pt]
        \multicolumn{9}{@{}l@{}}{
            \hspace{3pt}\textbf{RoboDojo}
        } \\

        \multirow{2}{*}{ASPIRE}
            & Claude Opus~5.5 & 4.5 & \rsiFinal{65.2}{+60.6} & 66.7 & \underline{0.651} & \textbf{0.324} & 0.056 & 148.93 \\
            & DeepSeek-V4.1-Flash & 3.0 & \rsiFinal{35.7}{+32.7} & 44.1 & 0.422 & 0.143 & 0.058 & 128.30 \\
        \addlinespace[1.5pt]

        \multirow{2}{*}{HarnessPAI}
            & GPT-6.2 Astra & 0.0 & \rsiFinal{\textbf{92.6}}{+92.6} & \textbf{93.7} & \textbf{0.937} & \textbf{0.324} & \textbf{0.029} & 88.14 \\
            & DeepSeek-V4.1-Flash & 0.0 & \rsiFinal{61.4}{+61.4} & 61.4 & 0.614 & 0.262 & \underline{0.040} & 236.67 \\
        \addlinespace[1.5pt]

        \multirow{2}{*}{EmbodiedEvo}
            & GPT-6.2 Astra & 77.0 & \rsiFinal{82.6}{+5.6} & 82.6 & 0.467 & -- & -- & 6.95 \\
            & DeepSeek-V4.1-Flash & 31.0 & \rsiFinal{58.1}{+27.2} & 62.6 & 0.519 & -- & -- & 30.39 \\
        \addlinespace[1.5pt]

        \multirow{2}{*}{RPent}
            & GPT-6.2 Astra & 81.1 & \rsiFinal{74.8}{-6.3} & 81.1 & 0.000 & -- & -- & 21.20 \\
            & DeepSeek-V4.1-Flash & 15.9 & \rsiFinal{53.9}{+38.0} & 53.9 & 0.451 & -- & -- & 32.38 \\
        \addlinespace[1.5pt]

        \multirow{2}{*}{ReWeave}
            & GPT-6.2 Astra & \textbf{82.2} & \rsiFinal{88.9}{+6.7} & 93.3 & 0.639 & 0.252 & 0.149 & 142.19 \\
            & DeepSeek-V4.1-Flash & 48.9 & \rsiFinal{72.2}{+23.3} & 76.7 & 0.544 & 0.287 & 0.051 & 221.51 \\
        \addlinespace[1.5pt]

        \multirow{2}{*}{ESI}
            & GPT-6.2 Astra & 42.2 & \rsiFinal{65.6}{+23.3} & 72.2 & 0.504 & 0.284 & 0.107 & 312.69 \\
            & DeepSeek-V4.1-Flash & 7.8 & \rsiFinal{22.2}{+14.4} & 27.8 & 0.225 & \underline{0.292} & 0.089 & 433.33 \\
        \bottomrule
    \end{tabularx}
        \par\smallskip
    \begin{minipage}{\textwidth}
        \scriptsize
        \textit{Note.} IS and EI are omitted (--) for RPent and EmbodiedEvo because each run contains only one evaluated update.
    \end{minipage}
\end{table*}

\paragraph{Cross-Task Transfer.}
To address RQ2 and RQ3, we compute the following metrics in both transfer directions, illustrated for $t_1 \rightarrow t_2$ in Fig.~\ref{fig:cross_task_setting}.

\textbf{Task-Specific Overfitting and Forgetting.}
To examine task-specific overfitting, we investigate whether gains on $t_1$ come at the expense of zero-shot performance on $t_2$. To examine forgetting, we assess whether subsequent adaptation to $t_2$ degrades performance on $t_1$. We quantify these effects using Forward Transfer (FWT) and Backward Transfer (BWT), respectively~\citep{lopezpaz2017gem}.
\begin{align}
    \mathrm{FWT} &= P_{S_T,t_2}-P_{S_0,t_2},
    \label{eq:fwt}\\
    \mathrm{BWT} &= P_{S_{T,K},t_1}-P_{S_T,t_1}.
    \label{eq:bwt}
\end{align}
Negative FWT despite source-task improvement suggests task-specific overfitting, while negative BWT indicates forgetting.

\textbf{Capability Transfer and Improvement Transfer.}\par\nobreak
RoboRSIBench~\citep{hu2026roborsibench} evaluates cross-task transfer by testing agents on unseen target tasks after practicing source tasks. This captures whether prior experience improves initial performance, but leaves open whether it also facilitates subsequent self-improvement.

We let $S_0$ and $S_T$ adapt to the same target task $t_2$, with respective performance gains $\Delta_0$ and $\Delta_T$. Adaptive Gain (AG) measures the final advantage of prior experience. It decomposes into forward transfer and the difference in adaptation gains:
\begin{equation}
    \label{eq:ag}
    \begin{aligned}
        \mathrm{AG}
        &= P_{S_{T,K},t_2}-P_{S_K,t_2} \\
        &= \underbrace{\mathrm{FWT}}_{\text{Capability Transfer}}
        + \underbrace{(\Delta_T-\Delta_0)}_{\text{Improvement Transfer}}.
    \end{aligned}
\end{equation}
\setcounter{topnumber}{1}
\section{Experiments}
\label{sec:experiment}

\begin{table*}[!t]
    \centering
    \caption{Bidirectional cross-task transfer on LIBERO-PRO and RoboDojo. Zero-shot and Final report target success before and after adaptation. Back Eval reports source success after target adaptation. Transfer effects are measured in percentage points (pp) and averaged over directions before rounding.}
    \label{tab:transfer_main}
    \footnotesize
    \setlength{\tabcolsep}{2.8pt}
    \renewcommand{\arraystretch}{1.04}

    \definecolor{ctBg}{HTML}{EDF3FA}
    \definecolor{ctUp}{HTML}{13704D}
    \definecolor{ctDown}{HTML}{B33A32}

    \newcommand{\ctEffect}[1]{%
        \ifdim#1pt>0pt\relax
            \textcolor{ctUp}{$+#1$}%
        \else
            \ifdim#1pt<0pt\relax
                \textcolor{ctDown}{$#1$}%
            \else
                $#1$%
            \fi
        \fi
    }

    \begin{tabularx}{\textwidth}{
        @{}llccccc
        *{2}{>{\columncolor{ctBg}\centering\arraybackslash}X}
        >{\columncolor{ctBg}}c
        >{\columncolor{ctBg}\centering\arraybackslash}X
    }
        \toprule
        \multirow{2}{*}{\textbf{Method}} &
        \multirow{2}{*}{\textbf{LLM}} &
        \multicolumn{2}{c}{\textbf{w/o Transfer (\%)}} &
        \multicolumn{3}{c}{\textbf{w/ Transfer (\%)}} &
        \multicolumn{4}{c}{
            \cellcolor{ctBg}\textbf{Transfer Effects (pp)}
        } \\
        \cmidrule(lr){3-4}
        \cmidrule(lr){5-7}
        \cmidrule(l){8-11}
        & & Zero-shot & Final
        & Zero-shot & Final & Back Eval
        & FWT & AG & $\mathrm{AG}{-}\mathrm{FWT}$ & BWT \\
        \midrule


        \rowcolor{black!5}[0pt][0pt]
        \multicolumn{11}{@{}l@{}}{
            \hspace{3pt}\textbf{LIBERO-PRO}
        } \\

        \multirow{2}{*}{ASPIRE}
            & Claude Opus~5.5 & 12.5 & 99.2 & 70.0 & 99.2 & 99.2 & \ctEffect{57.5} & \ctEffect{0.0} & \ctEffect{-57.5} & \ctEffect{0.0} \\
            & DeepSeek-V4.1-Flash & 0.6 & 91.1 & 37.5 & 69.0 & 38.7 & \ctEffect{36.9} & \ctEffect{-22.0} & \ctEffect{-58.9} & \ctEffect{-52.4} \\
        \addlinespace[1.5pt]

        \multirow{2}{*}{HarnessPAI}
            & GPT-6.2 Astra & 1.7 & 99.2 & 15.8 & 100.0 & 99.2 & \ctEffect{14.2} & \ctEffect{0.8} & \ctEffect{-13.3} & \ctEffect{0.0} \\
            & DeepSeek-V4.1-Flash & 0.0 & 99.2 & 0.0 & 97.5 & 98.3 & \ctEffect{0.0} & \ctEffect{-1.7} & \ctEffect{-1.7} & \ctEffect{-0.8} \\
        \addlinespace[1.5pt]

        \multirow{2}{*}{RPent}
            & GPT-6.2 Astra & 46.7 & 75.0 & 60.8 & 82.5 & 73.3 & \ctEffect{14.2} & \ctEffect{7.5} & \ctEffect{-6.7} & \ctEffect{-1.7} \\
            & DeepSeek-V4.1-Flash & 44.2 & 80.0 & 56.7 & 81.7 & 90.0 & \ctEffect{12.5} & \ctEffect{1.7} & \ctEffect{-10.8} & \ctEffect{10.0} \\
        \addlinespace[1.5pt]

        \multirow{2}{*}{ReWeave}
            & GPT-6.2 Astra & 76.7 & 92.5 & 88.3 & 96.7 & 95.8 & \ctEffect{11.7} & \ctEffect{4.2} & \ctEffect{-7.5} & \ctEffect{3.3} \\
            & DeepSeek-V4.1-Flash & 80.8 & 99.2 & 89.2 & 99.2 & 99.2 & \ctEffect{8.3} & \ctEffect{0.0} & \ctEffect{-8.3} & \ctEffect{0.0} \\
        \addlinespace[1.5pt]

        \multirow{2}{*}{Zetta}
            & GPT-6.2 Astra & 43.3 & 44.2 & 42.5 & 44.2 & 44.2 & \ctEffect{-0.8} & \ctEffect{0.0} & \ctEffect{0.8} & \ctEffect{0.0} \\
            & DeepSeek-V4.1-Flash & 55.0 & 62.5 & 53.3 & 53.3 & 63.3 & \ctEffect{-1.7} & \ctEffect{-9.2} & \ctEffect{-7.5} & \ctEffect{0.8} \\
        \midrule


        \rowcolor{black!5}[0pt][0pt]
        \multicolumn{11}{@{}l@{}}{
            \hspace{3pt}\textbf{RoboDojo}
        } \\

        \multirow{2}{*}{ASPIRE}
            & Claude Opus~5.5 & 4.5 & 65.2 & 14.4 & 74.4 & 55.6 & \ctEffect{9.9} & \ctEffect{9.3} & \ctEffect{-0.6} & \ctEffect{-9.6} \\
            & DeepSeek-V4.1-Flash & 3.0 & 35.7 & 15.6 & 52.2 & 54.4 & \ctEffect{12.5} & \ctEffect{16.5} & \ctEffect{4.0} & \ctEffect{18.7} \\
        \addlinespace[1.5pt]

        \multirow{2}{*}{HarnessPAI}
            & GPT-6.2 Astra & 0.0 & 92.6 & 12.0 & 75.9 & 65.6 & \ctEffect{12.0} & \ctEffect{-16.7} & \ctEffect{-28.7} & \ctEffect{-27.0} \\
            & DeepSeek-V4.1-Flash & 0.0 & 61.4 & 8.3 & 79.5 & 50.8 & \ctEffect{8.3} & \ctEffect{18.2} & \ctEffect{9.8} & \ctEffect{-10.6} \\
        \addlinespace[1.5pt]

        \multirow{2}{*}{EmbodiedEvo}
            & GPT-6.2 Astra & 77.0 & 82.6 & 64.8 & 81.1 & 72.6 & \ctEffect{-12.2} & \ctEffect{-1.5} & \ctEffect{10.7} & \ctEffect{-10.0} \\
            & DeepSeek-V4.1-Flash & 31.0 & 58.1 & 44.0 & 61.1 & 65.9 & \ctEffect{13.1} & \ctEffect{2.9} & \ctEffect{-10.2} & \ctEffect{7.8} \\
        \addlinespace[1.5pt]

        \multirow{2}{*}{RPent}
            & GPT-6.2 Astra & 81.1 & 74.8 & 64.4 & 73.3 & 63.3 & \ctEffect{-16.7} & \ctEffect{-1.5} & \ctEffect{15.2} & \ctEffect{-11.5} \\
            & DeepSeek-V4.1-Flash & 15.9 & 53.9 & 57.8 & 70.0 & 63.3 & \ctEffect{41.9} & \ctEffect{16.1} & \ctEffect{-25.8} & \ctEffect{9.4} \\
        \addlinespace[1.5pt]

        \multirow{2}{*}{ReWeave}
            & GPT-6.2 Astra & 82.2 & 88.9 & 83.3 & 84.4 & 87.8 & \ctEffect{1.1} & \ctEffect{-4.4} & \ctEffect{-5.6} & \ctEffect{-1.1} \\
            & DeepSeek-V4.1-Flash & 56.7 & 86.7 & 40.0 & 88.3 & 38.3 & \ctEffect{-16.7} & \ctEffect{1.7} & \ctEffect{18.3} & \ctEffect{-31.7} \\
        \bottomrule
    \end{tabularx}
    \par
\end{table*}

\subsection{Experimental Setup}
\label{sec:experimental_setup}

\paragraph{Methods and LLMs.}
We evaluate the methods summarized in Table~\ref{tab:methods} under two LLM settings. Existing RSI methods are often developed around specific LLM families, with their prompts, tool interfaces, and self-improvement workflows tailored to the capabilities and behaviors of these models. To preserve their native workflows, we first evaluate each method using a flagship model from its original LLM family. However, performance differences under this setting may arise from both the RSI methods and their underlying LLMs. We therefore additionally evaluate all methods with DeepSeek-V4.1-Flash as a shared backbone to enable controlled comparisons across methods.

\paragraph{Benchmarks and Tasks.}
We select LIBERO-PRO and RoboDojo for their broad coverage of existing RSI methods and complementary single-arm and dual-arm manipulation settings. We evaluate eight tasks from LIBERO-PRO and six from RoboDojo, organized into seven task pairs as detailed in Appendix~\ref{app:task_pairs}. We compute success rates over valid held-out episodes and weight tasks or transfer directions equally within each benchmark (Appendix~\ref{app:evaluation_details}).

\paragraph{Resource Budget.}
LLM token consumption varies substantially across execution modes. While CaP methods can execute generated programs without further LLM calls, AaP methods may repeatedly query the LLM throughout an episode. Consequently, a common token budget could afford different methods substantially different amounts of physical interaction. We therefore report the actual number of robot interaction steps and LLM tokens consumed per task, excluding held-out evaluation. Each training and evaluation episode is capped at 1{,}000 robot steps and 4{,}800 seconds of wall-clock time.

\begin{figure*}[!t]
    \centering
    \includegraphics[width=\textwidth]{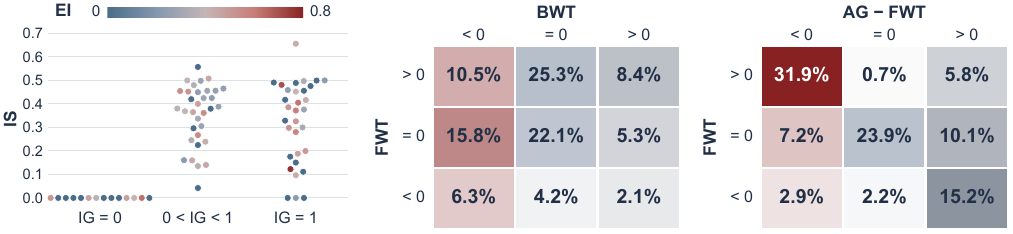}
    \par\vspace{2pt}
    {\scriptsize
    \makebox[0.36\textwidth]{(a) Improvement Dynamics}%
    \makebox[0.32\textwidth]{(b) Generalization and Retention}%
    \makebox[0.32\textwidth]{(c) Capability vs.\ Improvement Transfer}%
    }
    \caption{Single-task improvement and cross-task transfer. (a) Improvement trajectories grouped by IG and colored by EI. (b) Joint distribution of FWT and BWT. (c) Joint distribution of FWT and $\mathrm{AG}-\mathrm{FWT}$. Percentages are normalized over all observations within each heatmap.}
    \label{fig:experiment_results}
\end{figure*}

\begin{figure*}[t]
    \centering
    \includegraphics[width=0.86\linewidth]{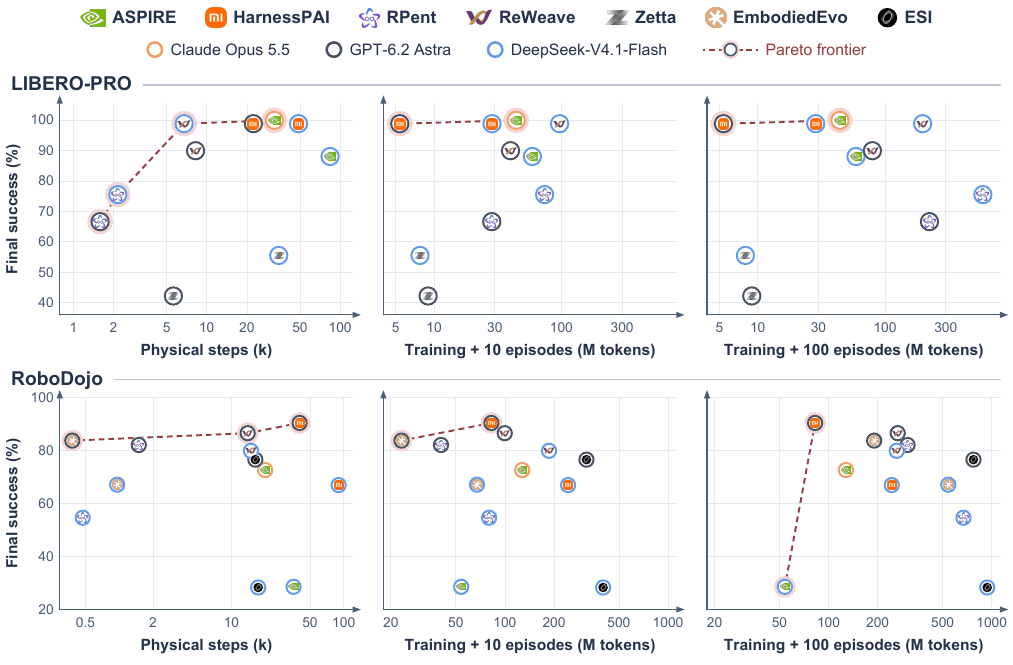}
    \caption{Pareto frontiers of final task success versus physical interaction steps (left) and total LLM token consumption after 10 (middle) and 100 (right) deployment episodes, averaged over shared tasks within each benchmark. Training steps quantify physical trial and error, while the two deployment scenarios capture the impact of recurring inference costs. All cost axes use logarithmic scales.}
    \label{fig:pareto}
\end{figure*}

\Needspace{9\baselineskip}
\subsection{Findings}
\label{sec:findings}

\takeaway{1}{Similar gains, different improvement dynamics.}
Agents achieving similar improvement gains can differ substantially in how they acquire and maintain these gains. As shown in Table~\ref{tab:single_main}, 81.8\% of experiments differ from others by at most 0.05 in IG on the same benchmark. Fig.~\ref{fig:experiment_results}(a) further illustrates that trajectories with identical IG span a wide range of IS values, while trajectories with and without regressions overlap across this range. Across both benchmarks, 54 of 81 multi-update trajectories (66.7\%) exhibit at least one regression. These observations highlight the complementary roles of IG, IS, and EI in characterizing self-improvement dynamics.

For example, 50\% of the experiments on LIBERO-PRO achieve nearly identical IG values (0.958--0.992). Within this group, IS ranges from 0.223 to 0.495, and EI ranges from 0.000 to 0.239.

\takeaway{2}{Forgetting is more frequent than negative forward transfer.} Across both benchmarks, forgetting is substantially more prevalent than task-specific overfitting. Among the 95 transfer directions with source-task improvement (Fig.~\ref{fig:experiment_results}(b)), 32.6\% exhibit forgetting ($\mathrm{BWT}<0$), compared with 12.6\% exhibiting signs of overfitting ($\mathrm{FWT}<0$). Moreover, in 67.7\% of cases exhibiting forgetting, agents lose at least half of the performance gains previously achieved on the source task.

Of the 42 directions in this subset with positive FWT, 23.8\% exhibit forgetting, suggesting that successful generalization does not guarantee the retention of previously acquired capabilities. For example, on LIBERO-PRO, ASPIRE with DeepSeek-V4.1-Flash exhibits forgetting in 62.5\% of transfer directions, while showing signs of overfitting in only 12.5\%.

\takeaway{3}{An initial advantage often shrinks during adaptation.}
In 44 of the 53 directions with positive FWT (83.0\%), the agent with prior experience gains fewer percentage points during adaptation than the agent starting from scratch (Fig.~\ref{fig:experiment_results}(c)). A higher starting score leaves less room for improvement. After normalizing each gain by the remaining gap to perfect performance, the agent with prior experience has a smaller relative gain in 21 of 42 eligible directions (Appendix~\ref{app:normalized_it}).

Across all 138 directions, 38.4\% show positive capability transfer and 31.2\% show positive improvement transfer. Only 5.8\% show both, while 10.1\% show positive improvement transfer despite zero FWT.
\begin{figure*}[!b]
    \centering
    \includegraphics[width=1\linewidth]{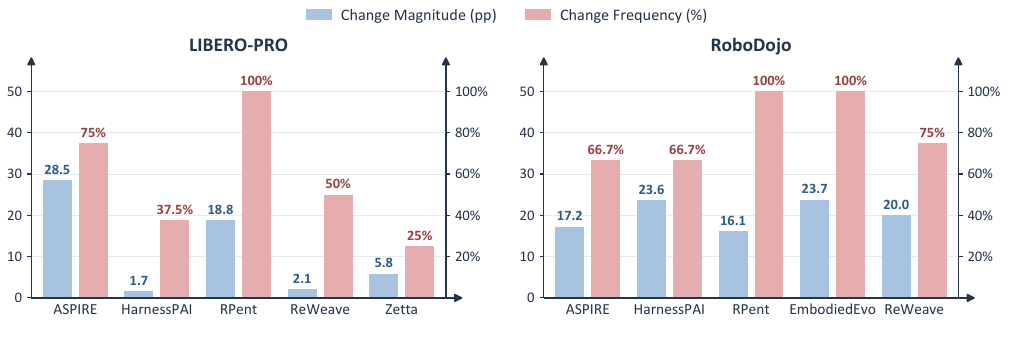}
    \caption{Sensitivity to task order. Bars show the magnitude (left axis) and frequency (right axis) of performance changes after reversing task order.}
    \label{fig:task_order}
\end{figure*}

\begin{figure*}[t]
    \centering
    \includegraphics[width=0.96\textwidth]{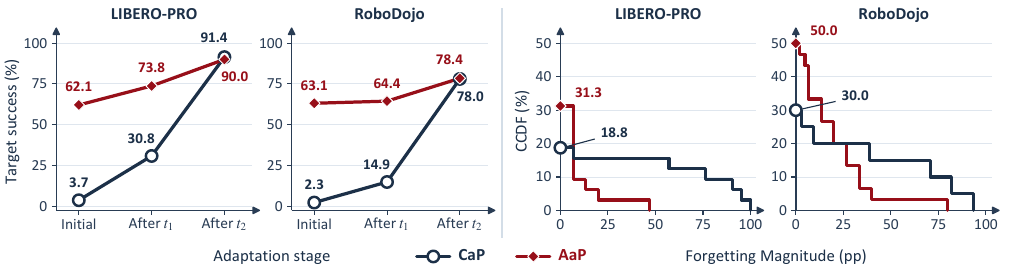}
    \par\vspace{2pt}
    {\footnotesize
    \makebox[0.50\textwidth]{(a) Capability Acquisition}%
    \makebox[0.50\textwidth]{(b) Capability Forgetting}%
    \par}
    \caption{Comparison of CaP and AaP across both benchmarks. (a) Target-task success rates across adaptation stages. (b) Complementary cumulative distribution function (CCDF) of forgetting magnitude.}
    \label{fig:execution_modes}
\end{figure*}

\Needspace{10\baselineskip}
\section{Analysis}
\label{sec:analysis}
\subsection{Cost--Performance Trade-offs}
Following the distinction between one-time optimization costs and recurring inference costs~\citep{kapoor2024agents}, we examine how the relative cost-effectiveness of different execution modes changes with deployment frequency. As shown in Table~\ref{tab:single_main}, token consumption varies substantially across methods. Since AaP agents invoke the LLM during each execution while CaP agents reuse generated programs without additional LLM inference, we consider both physical interaction steps during training and total token consumption under different deployment frequencies (Fig.~\ref{fig:pareto}). 

AaP accounts for 71.4\% of Pareto-optimal configurations with cost measured in physical interaction steps. This proportion drops to 25.0\% when considering total token consumption after 10 deployment episodes and to zero after 100. As deployment frequency increases, AaP accumulates inference costs, while CaP benefits from program reuse. These findings motivate combining online reasoning for exploration with reusable programs for deployment.

\subsection{Sensitivity to Task Order}
Prior studies in lifelong robot learning have shown that task ordering can substantially influence policy performance~\citep{liu2023libero}. The bidirectional transfer results in Table~\ref{tab:transfer_main} average over both task orders, potentially obscuring the influence of task ordering. We therefore examine how frequently and by how much reversing the task order affects final performance.

\Needspace{5\baselineskip}
Let $P_t^{A\rightarrow B}$ denote the final success rate on task $t$ after adapting to $A$ and then $B$. We measure the average absolute change as
\[
    \Delta_{\mathrm{order}}=\frac{1}{2}\sum_{t\in\{A,B\}}|P_t^{A\rightarrow B}-P_t^{B\rightarrow A}|.
\]
As shown in Fig.~\ref{fig:task_order}, reversing the task order affects 67.6\% of comparisons ($\Delta_{\mathrm{order}}>0$), with a mean change of 15.0 percentage points. These findings highlight the importance of task ordering and motivate further investigation into curriculum design for physical RSI agents.

\Needspace{7\baselineskip}
\subsection{Code as Policy or Agent as Policy?}

CaP and AaP differ fundamentally in how they execute tasks. While CaP relies on generated programs, AaP continuously reasons over observations during execution. Given the recurring inference costs of AaP (Fig.~\ref{fig:pareto}), we further investigate how these execution modes differ in capability acquisition and forgetting.

Before target-task adaptation, AaP leads CaP by 42.9 percentage points on LIBERO-PRO and 49.6 on RoboDojo (Fig.~\ref{fig:execution_modes}(a)). After adaptation, the absolute gaps narrow to 1.4 and 0.4 percentage points, respectively.
Pooling the two LLM settings within each benchmark, AaP exhibits more frequent forgetting than CaP on LIBERO-PRO (31.3\% vs.\ 18.8\%) and RoboDojo (50.0\% vs.\ 30.0\%) in the matched comparisons (Fig.~\ref{fig:execution_modes}(b)).
In AaP, memory updates may affect multiple tasks, though online reasoning can mitigate errors. In CaP, changes to critical program logic may cause systematic failures across episodes. These findings favor AaP when opportunities for practice are limited and CaP for repeated deployment after sufficient refinement, with regression testing to safeguard previously acquired skills.

\Needspace{9\baselineskip}
\section{Conclusion}
\label{sec:conclusion}
We introduce \ourgym{}, an evaluation framework that preserves the native logic of physical RSI methods. Our evaluation reveals that similar gains can mask differences in sustainability and stability. Across tasks, forgetting is more prevalent than overfitting, and prior experience improves both zero-shot performance and subsequent gains in only eight of 138 directions. While our evaluation focuses on task pairs, whether agents can continually acquire and retain capabilities over longer task sequences remains an open question.

\clearpage

\section*{Acknowledgements}

We gratefully acknowledge \href{https://www.byaidata.com/}{BYAIDATA} for providing LLM API credits that supported the large-scale experiments in this work.

\urlstyle{same}
\renewcommand{\bibfont}{\small}
\setlength{\bibsep}{5pt plus 1pt minus 1pt}
\Urlmuskip=0mu plus 2mu\relax
\bibliography{ref}
\bibliographystyle{rlc}

\clearpage
\appendix
\counterwithin*{table}{section}
\setlength{\textfloatsep}{10pt}
\setlength{\intextsep}{10pt}
\renewcommand{\thetable}{\thesection\arabic{table}}
\renewcommand{\theHtable}{appendix.\thesection.\arabic{table}}
\section{Detailed Experimental Settings}
\subsection{Task Selection and Pairing}
\label{app:task_pairs}

We construct seven task pairs based on shared manipulation skills or cognitive requirements and evaluate transfer in both directions, as summarized in Table~\ref{tab:transfer_pairs}.

\begin{table}[H]
    \centering
    \caption{Task pairs for cross-task transfer. LIBERO-PRO task descriptions are abbreviated for clarity.}
    \label{tab:transfer_pairs}
    \small
    \setlength{\tabcolsep}{4pt}
    \renewcommand{\arraystretch}{1.22}
    \begin{tabularx}{\textwidth}{
        @{}l
        *{4}{>{\raggedright\arraybackslash}X}
        @{}
    }
        \toprule
        \textbf{Pair} &
        \textbf{Task A} &
        \textbf{Task B} &
        \textbf{Shared Skills} &
        \textbf{Key Differences} \\
        \midrule

        \rowcolor{black!5}[0pt][0pt]
        \multicolumn{5}{@{}l@{}}{\hspace{3pt}\textbf{LIBERO-PRO}} \\

        Spatial
        & Bowl on cookie box to plate
        & Bowl next to ramekin to plate
        & Spatial grounding and pick-and-place
        & Spatial references and object positions \\

        \addlinespace[3pt]

        Goal
        & Place bowl inside top drawer
        & Place bowl on cabinet
        & Bowl grasping and transport
        & Placement target and drawer operation \\

        \addlinespace[3pt]

        Long
        & Turn on stove
        & Turn on stove and place moka pot
        & Stove knob manipulation
        & Additional pot placement subgoal \\

        \addlinespace[3pt]

        Object
        & Butter to basket
        & Ketchup to basket
        & Object identification and pick-and-place
        & Object geometry and grasp pose \\

        \midrule

        \rowcolor{black!5}[0pt][0pt]
        \multicolumn{5}{@{}l@{}}{\hspace{3pt}\textbf{RoboDojo}} \\

        Stacking
        & Stack Blocks
        & Stack Bowls
        & Grasping, alignment, and stacking
        & Object geometry and stacking constraints \\

        \addlinespace[3pt]

        Grasping
        & General Pickup
        & Classify Objects
        & Object recognition and grasping
        & Single-object pickup vs.\ category sorting \\

        \addlinespace[3pt]

        Memory
        & Cover Blocks
        & Press by Number
        & Memory and sequential execution
        & Spatial recall vs.\ action counting \\

        \bottomrule
    \end{tabularx}
\end{table}

\subsection{Evaluation Details}
\label{app:evaluation_details}

\paragraph{Sample Selection.}
Table~\ref{tab:analysis_samples} reports sample sizes. 
Depending on the evaluation configuration, each task and version uses 15--26 scored episodes. Policy execution failures and episode timeouts count as failures, while infrastructure interruptions without assigned outcomes are excluded.
We average scores before rounding. IS, EI and regression frequency use trajectories with at least two updates. We count a trajectory once if any update lowers its score. IG and IS require $P_0<1$, excluding two trajectories from Fig.~\ref{fig:experiment_results}(a).

A direction specifies a source task, a target task, a method and an LLM setting. Table~\ref{tab:transfer_main} covers 138 completed directions. On RoboDojo, ReWeave with DeepSeek has four of six directions, excluding Stack Blocks $\to$ Stack Bowls and General Pickup $\to$ Classify Objects. ESI contributes only single-task results. Figure~\ref{fig:experiment_results}(b) requires a positive source-task gain and valid FWT and BWT. Figure~\ref{fig:experiment_results}(c) requires initial and final target scores with and without prior experience.

\begin{table}[H]
    \centering
    \caption{Sample sizes for the experimental analyses
    across both benchmarks.}
    \label{tab:analysis_samples}
    \small
    \setlength{\tabcolsep}{4pt}
    \renewcommand{\arraystretch}{1.18}
    \begin{tabularx}{\textwidth}{
        @{}>{\raggedright\arraybackslash}Xlrrr@{}
    }
        \toprule
        \textbf{Analysis}
        & \textbf{Unit}
        & \textbf{LIBERO-PRO}
        & \textbf{RoboDojo}
        & \textbf{Total} \\
        \midrule

        Regression Frequency
        & Trajectories & 39 & 42 & 81 \\

        Improvement Dynamics
        & Trajectories & 37 & 42 & 79 \\

        Overfitting and Forgetting
        & Directions & 55 & 40 & 95 \\

        Capability and Improvement Transfer
        & Directions & 80 & 58 & 138 \\

        \midrule

        Cost--Performance Trade-offs
        & Configurations & 10 & 12 & 22 \\

        Sensitivity to Task Order
        & Paired comparisons & 40 & 28 & 68 \\

        Acquisition and Forgetting (CaP)
        & Directions per panel & 32 & 20 & 52 \\

        Acquisition and Forgetting (AaP)
        & Directions per panel & 32 & 30 & 62 \\

        \bottomrule
    \end{tabularx}
\end{table}

\paragraph{Zetta on LIBERO-PRO.} On Long~X (turn on the stove) and Object~X (place the butter in the basket), Zetta used zero LLM tokens under both models. The policy remained unchanged, so the same evaluation provides the initial and final scores. Each run succeeded in 15 of 15 test episodes. The step counts were 977 for Long~X and 1,586 for Object~X under each model.

\paragraph{Resource Accounting.}
Table~\ref{tab:single_main} averages recorded development tokens across tasks, including measured zeros and excluding missing costs. We use full development totals where available and sum recorded per-round usage otherwise. On LIBERO-PRO with DeepSeek, the token mean excludes Goal~Y and Long~X for RPent and Goal~Y for ReWeave. All success rates in that table use the full task set. Development costs exclude held-out evaluation.
For $N$ deployments, we estimate total LLM token use as
\begin{equation}
    C_{\mathrm{total}}(N)
    = C_{\mathrm{dev}}
    + N \cdot \overline{C}_{\mathrm{exec}},
    \label{eq:deployment_cost}
\end{equation}
where $C_{\mathrm{dev}}$ is the full development cost per task and
$\overline{C}_{\mathrm{exec}}$ is the mean token cost of one episode
with the final policy.

\paragraph{Matched Comparisons.}
Figure~\ref{fig:pareto} uses common tasks within each benchmark. On LIBERO-PRO, we use both tasks in the Spatial and Object pairs, Task~A of the Goal pair and Task~B of the Long pair (Table~\ref{tab:transfer_pairs}). On RoboDojo, we use Stack Blocks, Stack Bowls, General Pickup and Press by Number. For ReWeave with DeepSeek on LIBERO-PRO, we estimate execution cost from the four tasks with deployment records.

Figure~\ref{fig:task_order} includes task pairs with final target scores and source retests in both directions. For Fig.~\ref{fig:execution_modes}, CaP comprises ASPIRE and HarnessPAI. AaP comprises RPent and ReWeave on both benchmarks, plus EmbodiedEvo on RoboDojo. Within each LLM setting we retain directions shared by these methods, then pool the two settings and weight observations equally within each mode. Panel~(b) includes all matched source retests regardless of source-task gain.

\subsection{Normalized Improvement Transfer}
\label{app:normalized_it}

Absolute improvement transfer is susceptible to a ceiling effect, as a higher initial success rate leaves less room for further improvement. To account for differences in starting scores, we compare the fractions of the remaining gap closed during adaptation.
\begin{equation}
    \mathrm{IT}_{\mathrm{norm}}
    = \frac{f_T-p_T}{1-p_T} - \frac{f_0-p_0}{1-p_0}.
    \label{eq:normalized_it}
\end{equation}
Both terms use final scores, so a decline during adaptation yields a negative gain. We exclude the 11 directions with $p_T=1$ from both measures in Table~\ref{tab:normalized_it}.

\begin{table}[H]
    \centering
    \caption{Improvement transfer among directions with positive FWT and $p_T<1$. Negative is the share of directions with a value below zero. Overall means weight directions equally.}
    \label{tab:normalized_it}
    \small
    \setlength{\tabcolsep}{7pt}
    \renewcommand{\arraystretch}{1.15}
    \begin{tabular}{@{}lccccc@{}}
        \toprule
        \multirow{2}{*}{\textbf{Benchmark}}
        & \multirow{2}{*}{\textbf{Directions}}
        & \multicolumn{2}{c}{\textbf{Absolute IT}}
        & \multicolumn{2}{c}{\textbf{Normalized IT}} \\
        \cmidrule(lr){3-4}\cmidrule(lr){5-6}
        & & Mean (pp) & Negative (\%) & Mean & Negative (\%) \\
        \midrule
        LIBERO-PRO & 20 & $-25.33$ & 80.0 & $-0.112$ & 30.0 \\
        RoboDojo & 22 & $-24.07$ & 77.3 & $-0.422$ & 68.2 \\
        \midrule
        \textbf{Overall} & \textbf{42} & $\mathbf{-24.67}$ & \textbf{78.6} & $\mathbf{-0.275}$ & \textbf{50.0} \\
        \bottomrule
    \end{tabular}
\end{table}

On these 42 directions, the share with negative IT falls from 78.6\% to 50.0\% after normalization. Mean normalized IT remains negative on both benchmarks. Both measures depend on the estimated initial scores and the resources used during adaptation.

\end{document}